%% file: main.tex
\documentclass[letterpaper]{article} 
\usepackage{aaai2027}  
\usepackage[hyphens]{url}  
\usepackage{graphicx} 
\usepackage{natbib}  
\usepackage{caption} 
\usepackage{algorithm}
\usepackage{algorithmic}
\usepackage{subcaption}
\usepackage{newfloat}
\usepackage{listings}
\DeclareCaptionStyle{ruled}{labelfont=normalfont,labelsep=colon,strut=off} 
\floatstyle{ruled}
\newfloat{listing}{tb}{lst}{}
\floatname{listing}{Listing}

\usepackage{booktabs}

\input{config/preamble}

\title{\MethodName: Temporal Feature-Aware Dynamic Model Merging for Time Series Forecasting}
\author{
    Yuchen Liu\textsuperscript{\rm a,b},
    Binhang Qi\textsuperscript{\rm a,b,c},
    Hailong Sun\textsuperscript{\rm a,b}\corresponding
}
\affiliations{
    \textsuperscript{\rm a} State Key Laboratory of Complex \& Critical Software Environment (CCSE), Beihang University, Beijing, China\\
    \textsuperscript{\rm b} Hangzhou Innovation Institute of Beihang University, Hangzhou, China\\
    \textsuperscript{\rm c} National University of Singapore, Singapore, Singapore
}

\begin{document}

\maketitle

\input{0-abstract}


\input{1-intro}
\input{2-relatedwork}
\input{3-motivation}
\input{4-method}
\input{5-experiments}
\input{6-conclusion}

\bibliography{aaai2027}


\end{document}

%% file: config/preamble.tex
\usepackage[utf8]{inputenc}
\usepackage[T1]{fontenc}
\usepackage{amsmath,amssymb}
\usepackage{booktabs}
\usepackage{tabularx}
\usepackage{array}
\usepackage{multirow}
\usepackage{url}
\usepackage{xspace}
\usepackage{graphicx}
\usepackage[table]{xcolor}
\definecolor{rowblue}{RGB}{232,232,255}

\newcolumntype{Y}{>{\centering\arraybackslash}X}

\newcommand{\MethodName}{TS-Merging\xspace}

\newif\ifshowcomments
\showcommentstrue 
\ifshowcomments
\newcommand\qibh[1]{\textcolor{orange}{{[qibh: #1]}}}
\newcommand\sunhl[1]{\textcolor{teal}{{[SunHL: #1]}}}
\newcommand{\todo}[1]{\textcolor{red}{\textbf{TODO: #1}}}
\else
\newcommand\qibh[1]{}
\newcommand{\todo}[1]{}
\newcommand\sunhl[1]{}
\fi

%% file: 0-abstract.tex
\begin{abstract}
Existing model merging studies have focused primarily on image and text tasks, while their applicability to time series forecasting remains underexplored. 
We show that, unlike image or text samples that are typically treated as discrete instances, time series are locally continuous windows whose temporal patterns vary substantially within the same dataset and overlap across datasets, causing existing model merging methods to struggle with window-level adaptation and cross-expert knowledge integration.
Motivated by this observation, we propose \MethodName, a temporal feature-aware dynamic model merging method. \MethodName employs a lightweight router to infer how different experts would contribute to each input window based on its local temporal features and dynamically integrates their complementary knowledge. To improve efficiency, it further exploits the continuity of adjacent windows through batch-level routing and combines conflict-aware balanced sparsification with incremental updates to reduce parameter conflicts, memory usage, and model reconstruction overhead. Extensive experiments across diverse settings show that \MethodName consistently outperforms recent state-of-the-art model merging methods and even surpasses independently finetuned experts in several settings.
For example, on Moirai with prediction length 96, it outperforms the finetuned experts,  reducing normalized MASE, MAE, and WQL by 7.8\%, 6.9\%, and 10.7\%, respectively.
These results demonstrate that \MethodName provides an effective
solution to model merging in time series forecasting.
\end{abstract}

%% file: 1-intro.tex
\section{Introduction}

Task-specific finetuning of shared foundation models has produced many specialized checkpoints. Maintaining these experts separately incurs substantial storage and maintenance costs, whereas training a unified multi-task model typically requires joint access to task data, considerable computation, and may raise concerns over data sharing and privacy \cite{wortsman_model_2022,du2024parameter,kim2025task}. Model merging offers an efficient alternative by integrating finetuned experts directly in parameter space, typically through task vectors, i.e., the parameter differences between finetuned checkpoints and the pretrained model \cite{jin_dataless_2022,ilharco2023editingmodelstaskarithmetic,yang2024adamerging}. It enables the reuse of task-specific checkpoints without access to the original training data or additional joint retraining \cite{JMLR:v26:25-1243,he2026mergebench}, and has demonstrated effectiveness across vision and language tasks \cite{akiba_evolutionary_2025,li_deep_2025}.

\begin{figure}[t]
    \centering
    \includegraphics[width=\columnwidth]{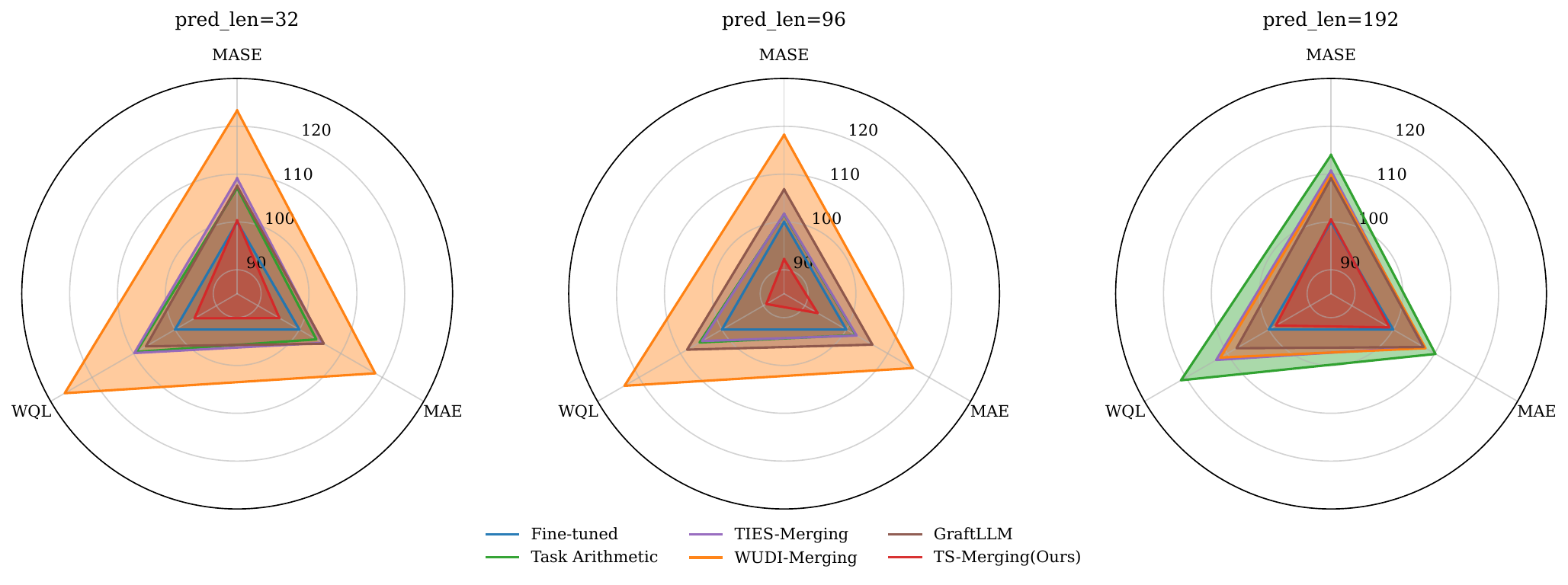}
    \caption{
    Performance comparison of different model merging methods on the Moirai model. Results are normalized by the corresponding finetuned model performance, lower values indicate better performance.
    }
    \label{fig:moirai_radar}
\end{figure}

As time-series foundation models are increasingly adapted to different domains and datasets, effectively consolidating their specialized forecasting capabilities has become an important practical problem. However, the applicability of model merging to time-series forecasting has not been sufficiently investigated.
Prior studies mainly validate model merging on tasks such as image classification, where samples are relatively independent and can often be associated with a task or domain through their semantic representations \cite{stoica2025model,dejorge2026taskalignmentsimpleeffective}.
Under this setting, dataset-level static merging or router-based expert selection can often align with task or domain identity, thereby achieving favorable merging performance. In contrast, the basic input unit in time series is a locally continuous temporal window rather than an independent sample \cite{nie2023a,wei2026tarfvae}. Different windows within the same dataset may correspond to distinct local dynamic states \cite{wang2024timemixer,ye2024frequency,lu2026towards}, while windows from different datasets may share transferable dynamic patterns, such as similar trends, volatility, and periodic variations. 
This structural difference limits the applicability of static merging methods, such as Task Arithmetic \cite{ilharco2023editingmodelstaskarithmetic}, TIES-Merging \cite{yadav2023ties}, and WUDI-Merging \cite{cheng2025whoever}, to time series forecasting. These methods determine the task vector combination at the dataset or task level and instantiate it as a single fixed merged model before inference, whose weights are then applied uniformly to all target datasets and test windows. Consequently, they cannot adapt to the dynamic variations among local windows within the same dataset or adjust the contributions of different task vectors according to the temporal features of the current window. Meanwhile, router-based expert selection methods, such as GraftLLM \cite{du2026knowledge}, can exploit domain-specialized knowledge, but they usually select only one expert at a time and thus fail to fully leverage the cross-domain complementarity among different experts. Therefore, these methods often lead to suboptimal results, as shown in Figure \ref{fig:moirai_radar}.

Motivated by these findings, we propose a temporal feature-aware dynamic model merging framework for time series forecasting, termed \MethodName. Instead of assigning fixed coefficients to task vectors, \MethodName learns the relation between local temporal features and task-vector scaling coefficients through a lightweight MLP Router. Given a small set of adaptation windows, the router is trained to infer how much each task vector could contribute under different local dynamic states. During inference, \MethodName extracts the local temporal features of the current input window and uses the trained Router to infer the contributions of different experts, thereby dynamically integrating their complementary knowledge and adapting the merged model to window-level variations.
To further reduce the cost of frequent merging, \MethodName exploits the continuity of adjacent time windows and adopts batch-level routing as the default implementation, allowing nearby windows with similar temporal states to share the same merged parameters.
In addition, we introduce a conflict-aware balanced sparsification method \cite{yang2025cabs} to assign task vector updates to sparse and less overlapping parameter positions, reducing cross-task conflicts and storage overhead.

Extensive experiments across multiple time series foundation models, prediction lengths, and numbers of merged tasks show that \MethodName consistently achieves superior or comparable performance to recent state-of-the-art alternatives, including WUDI-Merging \cite{cheng2025whoever} and GraftLLM \cite{du2026knowledge}. Notably, in several settings, \MethodName approaches or even surpasses the average performance of independently finetuned experts, demonstrating its ability to effectively integrate transferable complementary knowledge from different experts.
For example, in the eight-task merging setting with Moirai at prediction length of 96, \MethodName lowers the normalized MASE, MAE, and WQL scores by 14.6, 13.2, and 19.1 points compared with GraftLLM, by 26.0, 23.0, and 34.2 points compared with WUDI-Merging, and by 7.8, 6.9, and 10.7 points relative to the average finetuned expert performance.

Our contributions are summarized as follows:
\begin{itemize}
\item{To the best of our knowledge, we are the first to systematically study model merging for time series forecasting. We find that local windows exhibit intra-dataset heterogeneity and cross-dataset feature overlap, while expert preferences vary across windows, revealing the limitations of using a single fixed merged model in this setting.}
\item{We propose \MethodName, a temporal feature-aware dynamic merging method that infers expert contributions from local temporal features and dynamically integrates complementary knowledge across experts.  
The method further incorporates batch-level routing and conflict-aware balanced sparsification to reduce cross-task conflicts and dynamic merging overhead.}
\item{Extensive experiments show that \MethodName consistently outperforms compared methods and even surpasses finetuned experts in several settings, while ablation studies validate its balance between forecasting performance, inference time, and memory usage.}
\end{itemize}

%% file: 2-relatedwork.tex
\section{Related Work}
Existing model merging methods can be broadly categorized into data-free model merging and data-aware model merging, depending on whether they rely solely on model parameters or use task-related test samples and training statistics.
\subsection{Data-Free Model Merging}
Simple averaging provides an early and effective strategy for combining models in weight space, especially when finetuned models are derived from the same pretrained initialization \cite{izmailov2018averaging,wortsman_model_2022}.
Task Arithmetic \cite{ilharco2023editingmodelstaskarithmetic} formulates the parameter difference between a finetuned model and the pretrained model as a task vector, enabling task composition through simple vector operations. However, directly adding task vectors may introduce interference among task-specific parameter updates. To alleviate this issue, TIES-Merging \cite{yadav2023ties} trims small updates, resolves sign conflicts, and merges only sign-aligned parameters. EMR-Merging \cite{huang2024emr} elects a unified model and applies lightweight task-specific masks and rescalers to improve merging performance. TSV-Merge \cite{gargiulo2025task} studies task vectors at the layer level through singular value decomposition and reduces interference in the resulting low-rank spectral space. More recently, CABS \cite{yang2025cabs} improves sparsification-based merging by reducing parameter overlap and balancing retained weights across layers, while WUDI-Merging \cite{cheng2025whoever} exploits geometric relations among task vectors and suppresses inter-task interference based on their linear subspace structure. 
Although these methods alleviate expert interference, a performance gap remains relative to methods using limited test samples or training data statistics.

\subsection{Data-aware Model Merging}
Data-aware model merging guides the merging process with limited test samples or statistics estimated from training data. Fisher Merging \cite{matena_merging_2022} improves weight averaging by estimating parameter importance with the Fisher information matrix and assigning higher weights to more certain parameters. RegMean \cite{jin_dataless_2022} formulates model merging as a linear regression problem and uses layer-wise activation statistics to minimize the discrepancy between the merged model and individual models. Different from these methods that rely on training-related statistics, AdaMerging \cite{yang2024adamerging} learns task-wise or layer-wise merging coefficients by minimizing the entropy of predictions on unlabeled test samples. Representation Surgery \cite{wei2025representation} alleviates representation bias by minimizing feature-space discrepancies between the merged model and individual expert models. More recently, GraftLLM \cite{du2026knowledge} introduces a SkillPack-based modular framework for large language models, where task-specific knowledge is compressed into compact modules and routed during inference to reduce direct parameter conflicts.

Although the above methods have demonstrated their effectiveness in image and text tasks, they struggle to adapt to the window-level temporal variations and exploit cross-domain complementarity of time series data. 
In the following section, we examine these limitations and challenges, thereby motivating our proposed approach, \MethodName.

%% file: 3-motivation.tex
\section{Motivation}

Most existing model merging methods have been studied in tasks such as image classification, where they aim to identify a single set of merging coefficients that produces one merged model with favorable overall performance across all target datasets. From the perspective of the coefficient space, this amounts to finding a single point that provides a favorable global trade-off. Such a solution is more plausible when samples are relatively discrete and expert preferences are largely aligned with task or domain identity. However, time series differs fundamentally: its basic unit is a locally continuous window rather than an isolated sample. Local windows from different datasets may share similar trends, periodic patterns, or frequency-domain structures, while different windows within the same dataset may exhibit distinct local dynamics. Consequently, the preferred expert combination may vary across windows, making it difficult for a single fixed merged model to accommodate all target datasets and their heterogeneous local states.

\begin{figure}[t]
    \centering
    \begin{subfigure}[t]{0.48\columnwidth}
        \centering
        \includegraphics[width=\linewidth]{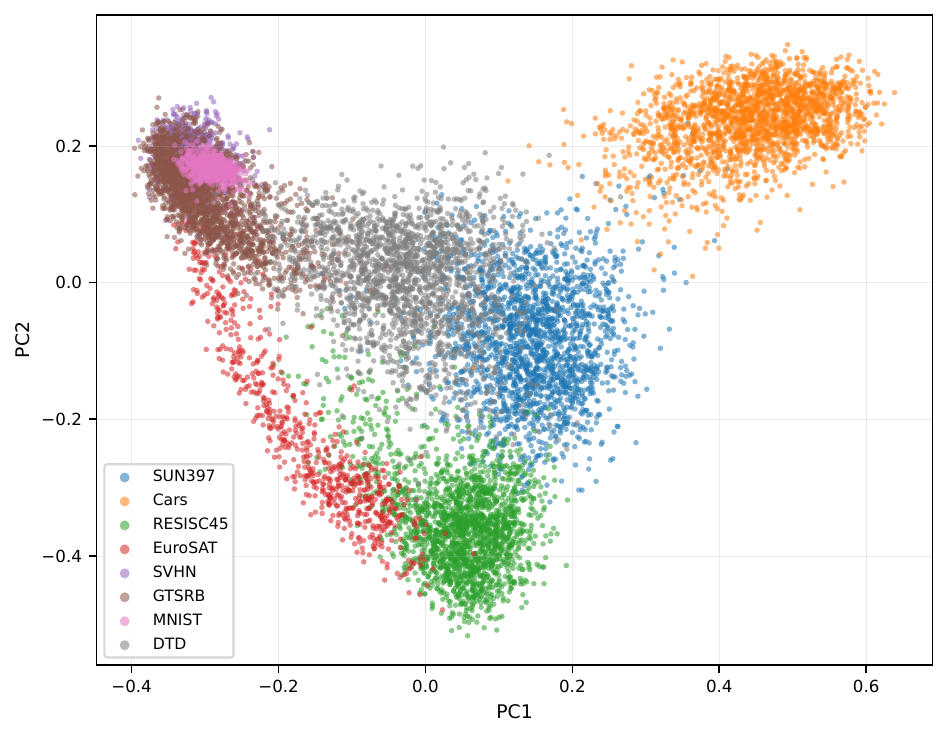}
        \caption{Image CLIP feature PCA.}
        \label{fig:motivation_image_pca}
    \end{subfigure}
    \hfill
    \begin{subfigure}[t]{0.48\columnwidth}
        \centering
        \includegraphics[width=\linewidth]{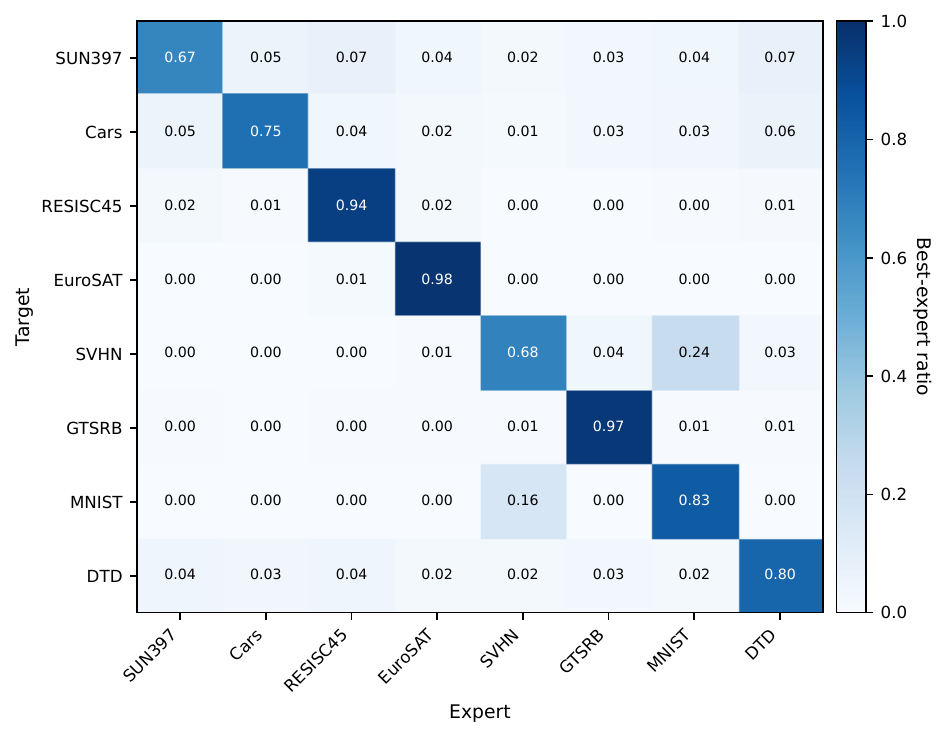}
        \caption{Image oracle expert ratio.}
        \label{fig:motivation_image_oracle}
    \end{subfigure}
    \begin{subfigure}[t]{0.48\columnwidth}
        \centering
        \includegraphics[width=\linewidth]{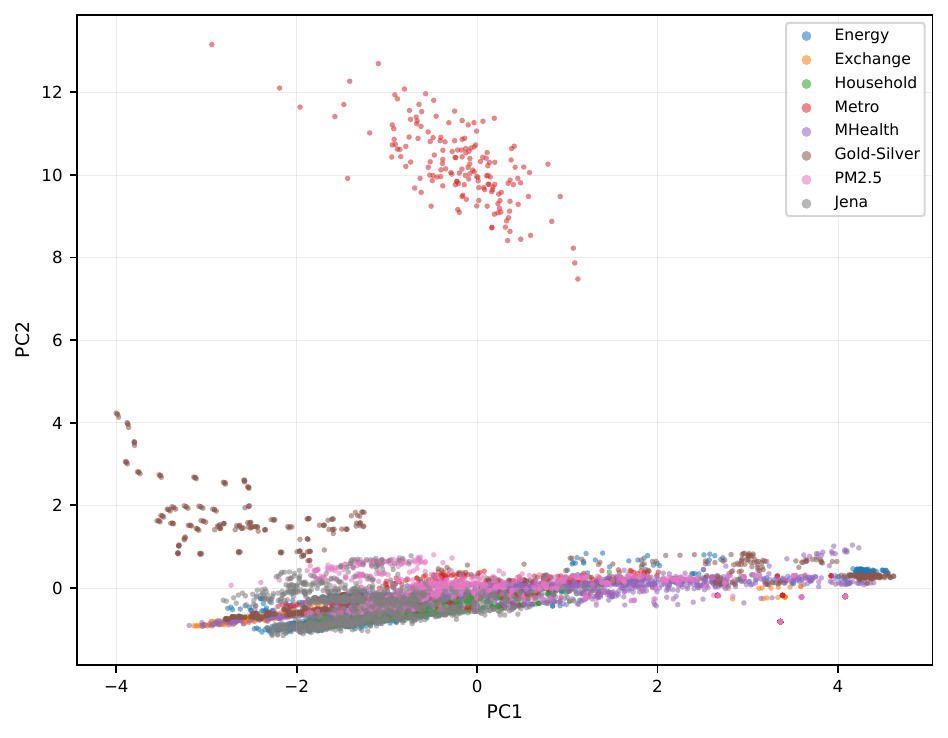}
        \caption{Temporal feature PCA.}
        \label{fig:motivation_temporal_pca}
    \end{subfigure}
    \hfill
    \begin{subfigure}[t]{0.48\columnwidth}
        \centering
        \includegraphics[width=\linewidth]{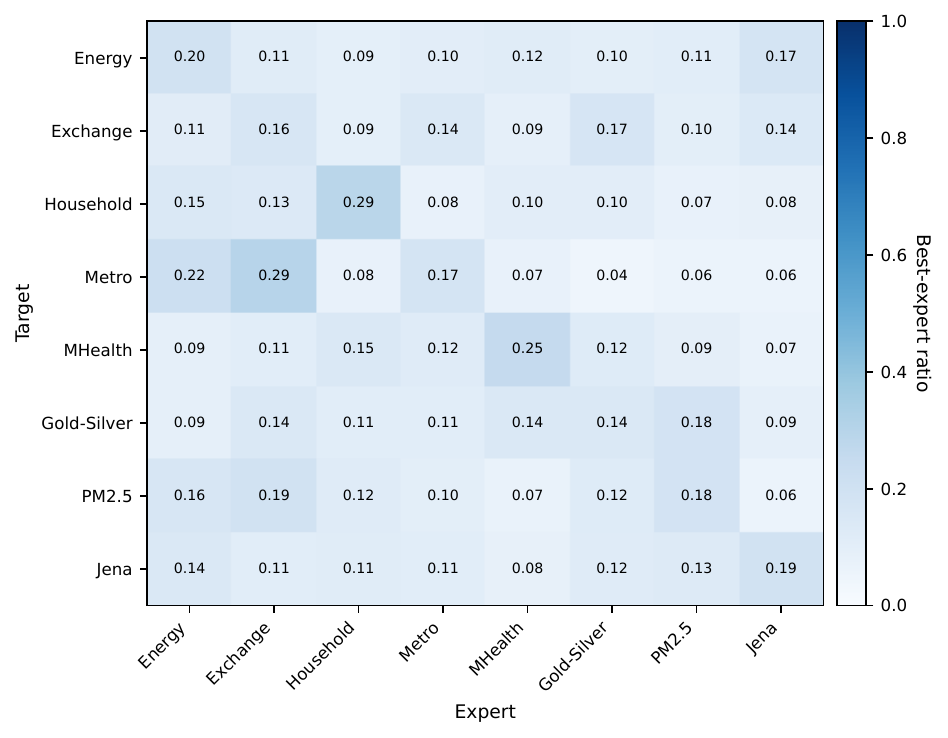}
        \caption{Temporal oracle expert ratio.}
        \label{fig:motivation_temporal_oracle}
    \end{subfigure}
    \caption{
    Motivation analysis of feature distributions and oracle expert preferences.
    }
    \label{fig:motivation_analysis}
\end{figure}

To examine the plausibility of using a single fixed merging configuration, we analyze sample-level feature distributions and oracle expert preferences, beginning with image model merging tasks.
Specifically, we use CLIP ViT-B/32 to extract semantic representations for images from eight image classification datasets commonly used in the model merging benchmark, FusionBench \cite{JMLR:v26:25-1243}. For each dataset, we perform class-balanced sampling from the test split, with at most 2,000 images per dataset and at most 80 images per class, and project the extracted features into a two-dimensional space using principal component analysis (PCA). As shown in Figure \ref{fig:motivation_image_pca}, different image datasets form relatively clear dataset-level clusters in the CLIP feature space, with evident dataset-level boundaries despite limited local overlap. This observation suggests that, in image model merging tasks, test samples can often be assigned to a specific dataset or domain based on their visual semantic representations. We further examine whether this dataset-level structure also determines expert preference. For each target dataset, we let all task-specific experts predict the same evaluation samples, select the expert with the lowest cross-entropy loss for each sample as the oracle best expert, and report the assignment distribution over experts. As shown in Figure \ref{fig:motivation_image_oracle}, the assignment matrix exhibits a clear diagonal pattern, where samples are predominantly assigned to the expert trained on the same dataset.
This indicates that expert preference in image classification is largely determined by dataset identity, supporting the plausibility of using a single fixed merged model across target datasets.

\begin{figure*}[t]
    \centering
    \includegraphics[width=\textwidth]{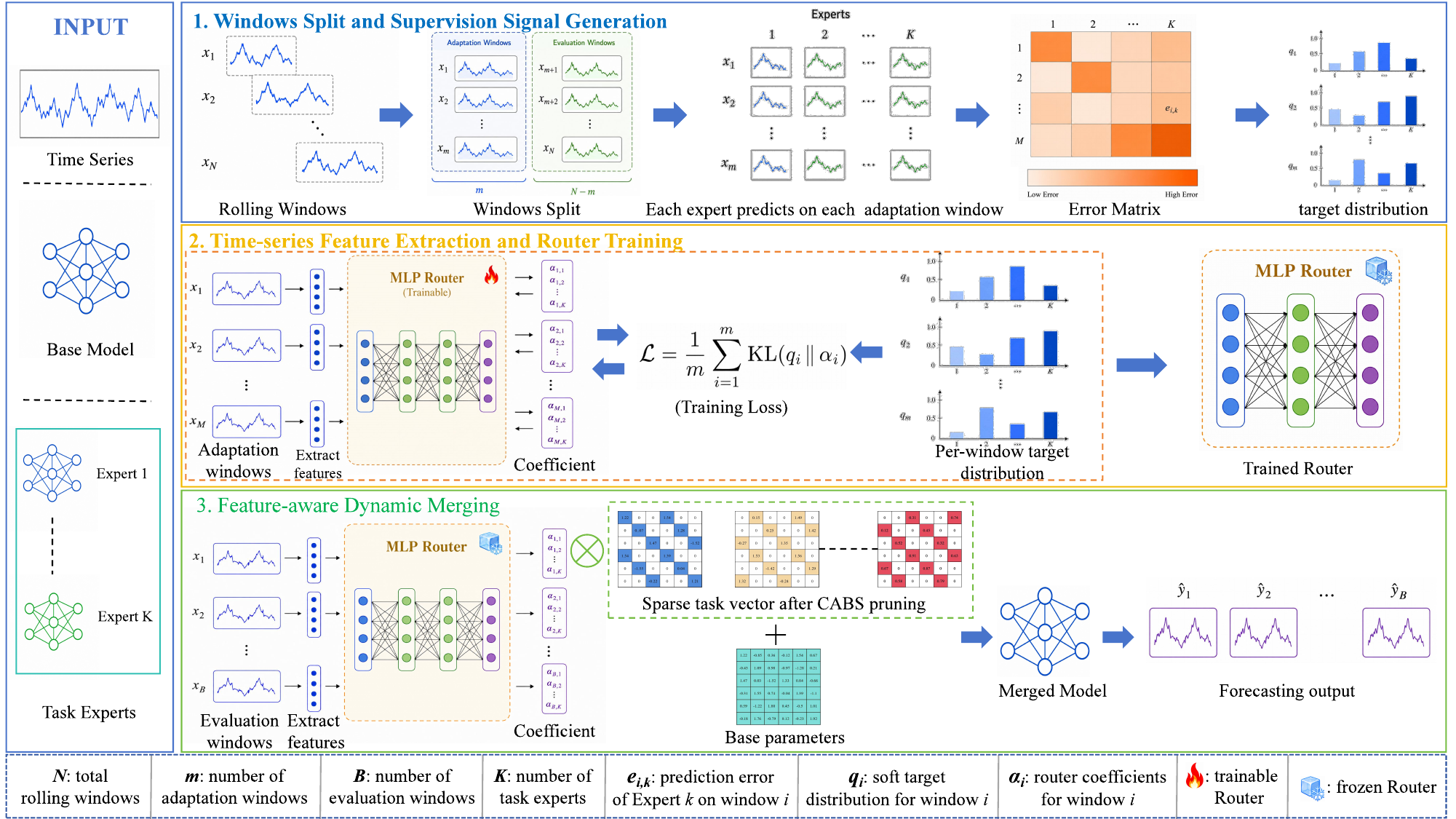}
    \caption{
    Overall framework of \MethodName. It uses adaptation windows to construct window-level supervision signals and to train a temporal feature-aware router, which dynamically adjusts task vector contributions for each evaluation window and merges with the base model for forecasting.
    }
    \label{fig:tfad_framework}
\end{figure*}

In contrast, window-level differences in time series forecasting more directly reflect dynamic characteristics. We sample up to 1,000 evenly spaced evaluation windows from each of the eight time series datasets for feature extraction and PCA visualization, with each window represented by a set of commonly used and interpretable temporal features that characterize its major local dynamics.
As shown in Figure \ref{fig:motivation_temporal_pca}, the distribution of time series windows exhibits a structure that is clearly different from that of image tasks: windows within the same dataset span a relatively large range in the feature space, while many windows from different datasets substantially overlap. 
These observations indicate that dataset identity alone is insufficient to characterize the local dynamics of individual time-series windows. Consequently, the merged model resulting from a single fixed coefficient vector may struggle to adapt to substantial variations among windows within the same dataset. Meanwhile, the overlap of local dynamics across datasets suggests that experts trained on other datasets may provide transferable knowledge for windows with similar local dynamics, which we further examine through oracle expert preference analysis.
As shown in Figure \ref{fig:motivation_temporal_oracle}, most datasets exhibit a certain diagonal advantage, indicating that the corresponding experts learn domain-related knowledge for the target datasets. However, experts from other datasets are also selected as the oracle best expert for a considerable proportion of windows, indicating that window-level expert preference is not entirely determined by dataset identity, but changes with local dynamic features.
These results reveal both domain specialization and window-level cross-domain complementarity, suggesting that a single fixed merging configuration may be insufficient to reflect the varying expert preferences across time-series windows.


These observations reveal two key limitations of existing model merging methods when applied to time series forecasting: (1) Most existing merging methods construct a single fixed model before inference and apply it uniformly across all target datasets and test windows, preventing expert contributions from adapting to window-level temporal variations; and (2) Recent router-based expert selection methods, such as GraftLLM \cite{du2026knowledge}, can exploit domain-specialized knowledge but typically select only one expert at a time, limiting their ability to leverage cross-domain complementarity. Addressing these limitations requires window-level dynamic merging, which raises three technical challenges:
(1) how to obtain reliable learning signals for task vector contributions from limited adaptation windows without access to the original task-specific training data;
(2) how to model the relationship between the local temporal characteristics of each input window and the corresponding task vector contributions while keeping the adaptation process lightweight; 
and (3) how to efficiently update the merged model as the coefficients vary while reducing the computation and memory overhead associated with repeated updates to the model parameters and the retention of multiple task vectors, and mitigating conflicts from task vector overlap.


%% file: 4-method.tex
\section{Methodology}

To address these challenges, we propose \MethodName, a temporal feature-aware dynamic model merging method for time series forecasting. As shown in Figure \ref{fig:tfad_framework}, \MethodName first splits the rolling windows into adaptation and evaluation windows. 
On the adaptation windows, expert prediction errors are converted into window-level learning signals, which supervise a lightweight MLP router that models the relationship between local temporal features and task vector contributions. During inference, the trained router predicts feature-conditioned merging coefficients for the evaluation windows, allowing the merged model to adapt expert contributions to their local temporal dynamics. To make dynamic merging efficient, TS-Merging further combines batch-level routing, CABS \cite{yang2025cabs} sparse strategy, and incremental parameter updates to reduce computation and memory overhead while mitigating cross-task conflicts.

Let $\theta_0$ denote the pretrained forecasting model and $\{\theta_k\}_{k=1}^{K}$ denote $K$ task-specific experts finetuned from the same base model. The task vector of expert $k$ is defined as $\tau_k = \theta_k-\theta_0$. Traditional static merging methods construct a single merged model before inference:
\begin{equation}
    \theta_{\mathrm{static}} = \theta_0 + \sum_{k=1}^{K} \alpha_k \tau_k,
\end{equation}
where $\alpha_k$ is fixed and shared by all test windows. In contrast, \MethodName dynamically determines the contribution of each task vector from the local temporal features of the input window. Given a window $w_i$, the dynamically merged model is formulated as:
\begin{equation}
    \theta_i = \theta_0 + \sum_{k=1}^{K} \alpha_{i,k} \tau_k,
\end{equation}
where $\alpha_{i,k}$ denotes the contribution of task vector $\tau_k$ for the current window.

\subsection{Temporal Feature-Aware Router Training}
For each target dataset, we construct rolling forecasting windows from the test split, following the standard model merging setting where task-specific training data are unavailable.
Each window is represented as $w_i = (x_i, y_i)$, where $x_i$ is the historical context window and $y_i$ is the future prediction horizon. These windows are then split into adaptation windows $\mathcal{W}_{\mathrm{adp}}$ and evaluation windows $\mathcal{W}_{\mathrm{eval}}$, where the default adaptation ratio is $20\%$. The adaptation windows are not used to update the task experts, they are only used to construct router supervision and train the lightweight router.

To obtain supervision for the router, each expert predicts on each adaptation window. Let $e_{i,k}$ denote the prediction error of expert $k$ on adaptation window $w_i$:
\begin{equation}
    e_{i,k} = \mathcal{L}\big(f_{\theta_k}(x_i), y_i\big),
\end{equation}
where $\mathcal{L}(\cdot)$ is the window-level normalized MAE used to compare expert predictions. This gives an error matrix $E \in {R}^{m \times K}$, where $m = |\mathcal{W}_{\mathrm{adp}}|$. 
Since lower error indicates that the corresponding expert is more suitable for the current window, we transform the expert errors into a continuous target distribution:
\begin{equation}
    q_{i,k}=\frac{\exp(-e_{i,k})}{\sum_{j=1}^{K}\exp(-e_{i,j})}.
\end{equation}
After obtaining the target distribution, we use the same temporal features as in the above motivation analysis to construct a lightweight feature vector $z_i = \psi(x_i)$ for each window, where $\psi(\cdot)$ characterizes the local dynamics of the input window, including window scale, mean, standard deviation, trend slope, first-order difference statistics, autocorrelation statistics, dominant period, frequency-domain statistics, moving average gap, and the normalized last value. The normalized feature vector is then fed into a lightweight MLP router $R_{\phi}$, which contains two hidden layers with hidden dimension 32. The router estimates the contribution distribution over experts for each window:
\begin{equation}
    \alpha_i=\mathrm{softmax}\big(R_{\phi}(\mathrm{Norm}(z_i))\big),
\end{equation}
where
$\alpha_i=[\alpha_{i,1}, \alpha_{i,2}, \ldots, \alpha_{i,K}], 
\sum_{k=1}^{K} \alpha_{i,k}=1$.
The router is trained to match the target distribution by minimizing:
\begin{equation}
    \mathcal{L}_{\mathrm{router}}=\frac{1}{m}\sum_{i=1}^{m}\mathrm{KL}\left(q_i \,\|\, \alpha_i\right),
\end{equation}
where KL denotes the Kullback-Leibler divergence.
Through this objective, the router is optimized to infer expert contributions from local temporal dynamics.
Notably, the router introduces negligible additional overhead, occupying only 7.16 KB of memory, requiring about 0.2 ms for a single forward pass, and finishing training within 7 seconds.

\subsection{Batch-level Dynamic Merging and Sparse Incremental Updates}
During inference, applying a separately merged model to every single evaluation window would be computationally expensive, because it would require extremely frequent parameter updates. Since sequential rolling windows often exhibit local continuity, \MethodName performs dynamic merging at the batch level by default to balance dynamic adaptability and inference efficiency. For a merge batch $\mathcal{B} \subset \mathcal{W}_{\mathrm{eval}}$, the router estimates the expert contributions for each window, $\{\alpha_i\}_{i\in\mathcal{B}}$, which are then averaged as:
\begin{equation}
    \bar{\alpha}_{\mathcal{B}}=\frac{1}{|\mathcal{B}|}\sum_{i\in\mathcal{B}}\alpha_i.
\end{equation}
The batch-level merged model is then formulated as:
\begin{equation}
\theta_{\mathcal{B}}=\theta_0+\sum_{k=1}^{K}\bar{\alpha}_{\mathcal{B},k}\tau_k.
\end{equation}

To further reduce the memory cost of keeping multiple dense task vectors and mitigate parameter conflicts among them, we adopt CABS \cite{yang2025cabs} to construct sparse task vectors, which places multiple task vectors at disjoint parameter positions within the storage budget of a single dense task vector. Given a binary mask $M_k$ for task vector $\tau_k$, the sparse task vector is defined as $\tilde{\tau}_k = M_k \odot \tau_k$. Conceptually, the sparse merged model is defined as:
\begin{equation}
\theta_{\mathcal{B}}=\theta_0+\sum_{k=1}^{K}\bar{\alpha}_{\mathcal{B},k}
\tilde{\tau}_k.
\end{equation}
Directly instantiating this formulation for every batch would require keeping the base model for repeated reconstruction. To further reduce peak memory and reconstruction overhead, \MethodName instead maintains a single active model and applies sparse updates based on coefficient differences between consecutive batches, avoiding an additional dense base model in GPU memory.
Let $\bar{\alpha}_{t-1}$ and $\bar{\alpha}_{t}$ denote the coefficients of two consecutive merge batches. We compute $\Delta \alpha_t=\bar{\alpha}_{t}-
\bar{\alpha}_{t-1}$, and update the active model:
\begin{equation}
    \theta_t=\theta_{t-1}+\sum_{k=1}^{K}\Delta\alpha_{t,k}\tilde{\tau}_k.
\end{equation}

%% file: 5-experiments.tex
\begin{table*}[t]
\centering
{\small
\begin{tabular*}{\textwidth}
{@{\extracolsep{\fill}}lccccccccc@{}}
\toprule
Method
& \multicolumn{3}{c}{Moirai}
& \multicolumn{3}{c}{TTM}
& \multicolumn{3}{c}{Chronos} \\
\cmidrule(lr){2-4}
\cmidrule(lr){5-7}
\cmidrule(lr){8-10}
& MASE & MAE & WQL
& MASE & MAE & WQL
& MASE & MAE & WQL \\
\midrule

\multicolumn{10}{c}{\textit{Prediction length = 32}} \\
\midrule
Pretrained
& 1.930 & 0.544 & 0.165
& 1.298 & 0.558 & 0.200
& 1.158 & 0.528 & 0.139\\
Finetuned
& 100.0 & 100.0 & 100.0
& 100.0 & 100.0 & 100.0
& 100.0 & 100.0 & 100.0 \\
\midrule
Task Arithmetic
& \underline{107.1} & \underline{104.1} & 109.3
& 105.1 & 102.0 & 105.8
& 112.7 & 113.1 & 113.1 \\
TIES-Merging
& 109.1 & 105.6 & 109.8
& \underline{101.3} & \underline{100.0} & \underline{103.7}
& 107.0 & 107.1 & \underline{107.7} \\
WUDI-Merging
& 123.3 & 118.3 & 126.6
& 116.9 & 109.1 & 115.4
& 213.5 & 195.7 & 205.1 \\
GraftLLM
& 107.5 & 105.9 & \underline{107.0}
& 103.7 & 102.5 & 104.5
& \underline{103.9} & \underline{105.4} & 116.7 \\
\textbf{\MethodName (Ours)}
& \textbf{100.3} & \textbf{95.2} & \textbf{95.3}
& \textbf{99.1} & \textbf{99.9} & \textbf{103.1}
& \textbf{103.7} & \textbf{105.0} & \textbf{107.3} \\

\midrule
\multicolumn{10}{c}{\textit{Prediction length = 96}} \\
\midrule
Pretrained
& 2.447 & 0.772 & 0.187
& 1.793 & 0.747 & 0.215
& 1.815 & 0.775 & 0.169 \\
Finetuned
& 100.0 & 100.0 & 100.0
& 100.0 & 100.0 & 100.0
& 100.0 & 100.0 & 100.0 \\
\midrule
Task Arithmetic
& \underline{101.6} & \underline{102.3} & 105.4
& 109.4 & 106.8 & 109.9
& 117.8 & 116.0 & 114.3 \\
TIES-Merging
& 101.7 & 102.5 & \underline{104.8}
& 108.4 & 106.2 & 109.7
& 108.8 & 107.6 & \underline{104.5} \\
WUDI-Merging
& 118.2 & 116.1 & 123.5
& 106.9 & 105.2 & 107.9
& 196.9 & 184.4 & 181.5 \\
GraftLLM
& 106.8 & 106.3 & 108.4
& \underline{102.2} & \underline{102.1} & \textbf{102.9}
& \underline{107.0} & \textbf{104.3} & 105.8 \\
\textbf{\MethodName (Ours)}
& \textbf{92.2} & \textbf{93.1} & \textbf{89.3}
& \textbf{101.3} & \textbf{101.5} & \underline{104.4}
& \textbf{104.9} & \underline{104.4} & \textbf{103.1} \\

\midrule
\multicolumn{10}{c}{\textit{Prediction length = 192}} \\
\midrule
Pretrained
& 3.686 & 1.065 & 0.205
& 2.425 & 0.927 & 0.234
& 2.421 & 0.963 & 0.186 \\
Finetuned
& 100.0 & 100.0 & 100.0
& 100.0 & 100.0 & 100.0
& 100.0 & 100.0 & 100.0 \\
\midrule
Task Arithmetic
& 114.0 & 110.2 & 121.2
& 111.4 & 107.8 & 112.0
& 122.2 & 120.4 & 118.4 \\
TIES-Merging
& 110.7 & \underline{107.2} & 112.7
& 108.4 & 106.1 & 109.9
& 110.6 & 109.1 & 106.4 \\
WUDI-Merging
& 109.8 & 107.8 & 111.7
& 127.0 & 118.9 & 124.8
& 217.9 & 209.9 & 191.6 \\
GraftLLM
& \underline{109.1} & 107.3 & \underline{107.8}
& \underline{106.4} & \underline{105.3} & \underline{109.1}
& \underline{104.6} & \textbf{101.2} & \textbf{101.7} \\
\textbf{\MethodName (Ours)}
& \textbf{100.5} & \textbf{99.1} & \textbf{98.3}
& \textbf{101.8} & \textbf{101.8} & \textbf{105.3}
& \textbf{103.9} & \underline{103.7} & \underline{102.8} \\

\bottomrule
\end{tabular*}
}
\caption{Normalized average forecasting errors across eight datasets under different prediction lengths. Lower values indicate better performance.  
The best and second-best results among merging methods are shown in bold and underlined, respectively.}
\label{tab:main_results_all_lengths}
\end{table*}

\section{Experiments}

\subsection{Experimental Setup}

\textbf{Datasets and Models.}
We use eight datasets spanning diverse time series domains: building energy consumption (Energy\_Building), exchange rates (Exchange\_Rate), household electricity usage (Household\_Power), traffic flow (Metro\_Traffic), mobile health sensing (MHealth), commodity and risk indicators (Gold\_Silver\_GPR), air quality (PRSA\_PM25), and climate records (Jena\_Climate). 
We treat each variable as an individual series and evaluate \MethodName on three representative time series foundation models: Chronos \cite{ansari2024chronos}, Moirai \cite{woo2024unified}, and TTM \cite{ekambaram2024tiny}. Further details are provided in Supplementary Part A.

\textbf{Baselines and Experiment Details.}
We compare \MethodName with representative model merging and expert selection baselines, including Task Arithmetic \cite{ilharco2023editingmodelstaskarithmetic}, TIES-Merging \cite{yadav2023ties}, and two recent state-of-the-art methods, WUDI-Merging \cite{cheng2025whoever} and GraftLLM \cite{du2026knowledge}. Following Chronos \cite{ansari2024chronos}, we use Mean Absolute Scaled Error (MASE) and Weighted Quantile Loss (WQL) to evaluate point and probabilistic forecasting performance, and additionally report Mean Absolute Error (MAE). All experiments use a context length of 512 and evaluate multiple prediction lengths and numbers of merged tasks. For \MethodName, the Router is implemented as a lightweight two-layer MLP with hidden dimension 32 and trained for 200 epochs with a learning rate of $1\times10^{-3}$, and batch-level routing uses a default batch size of 64. 
All baselines follow their default hyperparameters unless otherwise specified. More implementation details are provided in Supplementary Part B.

\subsection{Main Results}
To avoid aggregate results being dominated by datasets with larger error scales, we follow WUDI-Merging by normalizing the score of each method on each dataset and metric by the corresponding finetuned expert score, with the latter set to 100, and then report their average results. The complete unnormalized results are provided in Supplementary Part C. As shown in Table \ref{tab:main_results_all_lengths}, which reports the merging results averaged over eight datasets across three forecasting models and multiple prediction lengths, \MethodName achieves clearly superior overall performance. Except for a few metrics where it is comparable to or slightly behind the second-best result, \MethodName consistently outperforms the compared methods and even surpasses the finetuned experts in several settings. For example, on Moirai with prediction length 96, it reduces MASE, MAE, and WQL by 7.8\%, 6.9\%, and 10.7\%, compared with the finetuned experts. These results further confirm our observation that different experts provide complementary knowledge for local time-series windows, and that \MethodName effectively exploits such complementarity to achieve more accurate forecasts.

\begin{figure}[t]
    \centering
    \includegraphics[width=\columnwidth]{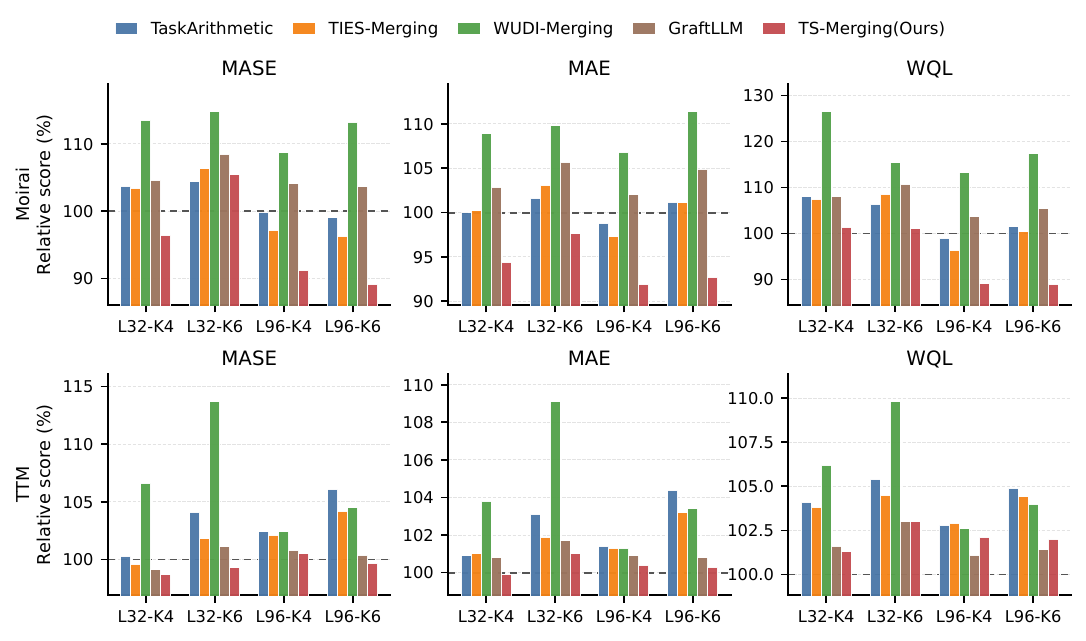}
    \caption{Comparison of merging methods under different prediction lengths and numbers of merged tasks on Moirai and TTM. Here, $L$ denotes the prediction length and $K$ denotes the number of merged tasks. Lower values are better.}
    \label{fig:task_number_comparison}
\end{figure}

\begin{table}[t]
\centering
{\small
\begin{tabular*}{\columnwidth}
{@{\extracolsep{\fill}}lcccc@{}}
\toprule
Method & MASE & MAE & WQL & Time (s) \\
\midrule
\multicolumn{5}{c}{\textit{Prediction length = 32}} \\
\midrule
Finetuned
& 100.0 & 100.0 & 100.0 & -- \\
\midrule
\textbf{\MethodName}
& \textbf{100.3} & \textbf{95.2} & \textbf{95.3}
& \textbf{305.8} \\
w/o CABS\&IU
& 94.8 & 94.0 & 95.2
& 623.6\\
\midrule
Instance-level Mixed
& 97.8 & 94.6 & 93.7 & 3006.2 \\
Instance-level Top-1
& 101.6 & 96.7 & 94.8 & 2424.7 \\
Dataset-level Mixed
& 110.0 & 98.0 & 97.9 & 267.6 \\
\midrule
\multicolumn{5}{c}{\textit{Prediction length = 96}} \\
\midrule
Finetuned
& 100.0 & 100.0 & 100.0 & -- \\
\midrule
\textbf{\MethodName}
& \textbf{92.2} & \textbf{93.1} & \textbf{89.3}
& \textbf{139.5} \\
w/o CABS\&IU
& 92.7 & 93.6 & 91.8
&  413.6\\
\midrule
Instance-level Mixed
& 91.8 & 93.0 & 87.4 & 2359.0 \\
Instance-level Top-1
& 98.0 & 97.1 & 91.7 & 1969.7 \\
Dataset-level Mixed
& 94.8 & 95.2 & 91.8 & 110.4 \\
\bottomrule
\end{tabular*}
}
\caption{Ablation study of routing granularity and sparse incremental merging on Moirai at prediction lengths 32 and 96. Lower values indicate better performance, and boldface denotes the default \MethodName configuration.}
\label{tab:moirai_routing_ablation}
\end{table}

\begin{table}[t]
\centering
{\small
\begin{tabular*}{\columnwidth}
{@{\extracolsep{\fill}}lcccc@{}}
\toprule
Variant & MASE & MAE & WQL & Mem. (GB) \\
\midrule
\textbf{\MethodName}
& 100.3  & 95.2 & 95.3 & \textbf{0.90}  \\
\midrule
w/o CABS
& 94.7 & 94.0 & 95.0 &  3.21\\
w/o IU
& 100.3 & 95.2 & 95.3 &  1.24\\
w/o CABS \& IU
& 94.8 & 94.0 & 95.2 & 3.55 \\
\bottomrule
\end{tabular*}
}
\caption{Memory ablation of CABS and incremental update on Moirai at prediction length 32. IU denotes incremental update, and Mem. denotes peak GPU memory.}
\label{tab:cabs_incremental_memory_ablation}
\end{table}

To further examine whether this advantage persists with different numbers of merged tasks, Figure \ref{fig:task_number_comparison} compares the performance of different merging methods on Moirai and TTM at prediction lengths 32 and 96. \MethodName consistently achieves the lowest or near-lowest normalized errors across all evaluated configurations, with particularly pronounced advantages on Moirai. Detailed results underlying these comparisons are provided in Supplementary Part D. Together with the results in Table \ref{tab:main_results_all_lengths}, these findings show that its advantage is maintained as the number of merged tasks increases, demonstrating the effectiveness and robustness of \MethodName across different task numbers.

\subsection{Ablation Study}
We investigate routing granularity and expert combination by comparing the default batch-level mixed routing of \MethodName with its instance-level mixed, instance-level Top-1, and dataset-level mixed variants, while keeping all other method components unchanged. As shown in Table \ref{tab:moirai_routing_ablation}, on Moirai with prediction length 96, instance-level mixed routing provides only marginal accuracy gains but incurs a 16.9$\times$ inference-time overhead. Instance-level Top-1 routing is also 14.1$\times$ slower than the default and performs consistently worse, confirming that mixed routing more effectively exploits complementary expert knowledge than selecting a single expert. Following the procedure in Figure \ref{fig:tfad_framework}, our dataset-level variant still learns expert preferences from temporal features but aggregates them into a single global coefficient vector shared across all datasets. Although this coarse-grained strategy slightly reduces inference time, it leads to clear performance degradation because it cannot adapt to input window variations.
Nevertheless, it still clearly outperforms the baselines in Table \ref{tab:main_results_all_lengths}, confirming the effectiveness of inferring expert contributions from temporal features even with a single global coefficient vector. 
Overall, the small gap between instance-level and batch-level mixed routing further supports the continuity of adjacent windows, allowing them to share a common expert combination with little accuracy loss. We therefore adopt batch-level mixed routing as the default for its favorable balance between forecasting accuracy and inference efficiency. 
Results on TTM and detailed results for Table \ref{tab:moirai_routing_ablation} are provided in Supplementary Part E.

We further investigate the effects of CABS and incremental update (IU) on memory and reconstruction efficiency. As shown in Table \ref{tab:cabs_incremental_memory_ablation}, the complete design reduces peak GPU memory by 72.0\%, 27.4\%, and 74.6\% compared with removing CABS, IU, and both components, respectively. 
Although CABS incurs a small accuracy loss, it substantially reduces the memory required to retain multiple expert vectors, while IU further lowers memory consumption and the time overhead of frequent model construction without affecting forecasting performance. Together, CABS and IU achieve a favorable balance between predictive accuracy and memory efficiency, making dynamic multi-expert merging more practical. Detailed results in Supplementary Part E.

%% file: 6-conclusion.tex
\section{Conclusion}
In this work, we study model merging for time series forecasting and show that a single fixed merged model cannot adequately capture heterogeneous local dynamics or exploit cross-dataset complementarity among time-series windows. Therefore, we propose \MethodName, which uses a lightweight router to infer window-specific task vector contributions from local temporal features and guide dynamic expert fusion during inference.
Extensive experimental results show that \MethodName consistently outperforms the compared model merging methods, and even surpasses independently finetuned experts in several settings. Future work will extend \MethodName to other modalities and investigate the broader applicability of feature-aware dynamic model merging.